\documentclass{article} 
\usepackage{iclr2027_conference,times}

\usepackage{amsmath,amsfonts,bm}

\def\eqref#1{equation~\ref{#1}}

\def\1{\bm{1}}

\DeclareMathAlphabet{\mathsfit}{\encodingdefault}{\sfdefault}{m}{sl}
\SetMathAlphabet{\mathsfit}{bold}{\encodingdefault}{\sfdefault}{bx}{n}

\usepackage{hyperref}
\usepackage{url}
\usepackage{float}
\usepackage{graphicx}
\usepackage{xcolor}
\newcommand{\rev}[1]{#1}
\title{Decision Instability Beyond Retrieval Metrics in Consolidated Agent Memory}

\author{
Unmesa Ray \& JeeWoong Park \\
Department of Civil and Environmental Engineering and Construction \\
University of Nevada, Las Vegas \\
Las Vegas, NV 89154, USA \\
\texttt{\{unmesa.ray,jee.park\}@unlv.edu}
}

\iclrfinalcopy
\usepackage{booktabs}
\usepackage{graphicx}
\begin{document}

\maketitle

\begin{abstract}
Language agents increasingly consolidate stored experiences to operate under bounded memory, yet consolidated memory is commonly evaluated by whether relevant information remains retrievable. We show that retrieval preservation does not imply preservation of the decisions supported by memory. Using a controlled intervention that holds target queries and outcome labels fixed while storing the same experiences in either original or consolidated form, we trace the effects of consolidation through the representation $\rightarrow$ retrieval $\rightarrow$ decision pathway. Aggregate retrieval success (Hit@3 of 87.06\% in both conditions) and downstream accuracy remain nearly unchanged. Despite this aggregate stability, consolidation substantially reorganizes retrieved evidence and produces decision changes beyond ordinary repeat variability, with cross-condition disagreement exceeding same-memory disagreement by \rev{5.24 percentage points in the primary configuration across five repeats (5.40 pooled across consumers). Crossed controls indicate that changes in retrieved-experience identity contribute more strongly to this instability than changes in representation alone.} This instability concentrates on a reproducible subset of experiences: vulnerable instances recur \rev{$3.88\times$ above category-adjusted expectation under consumer-model substitution and $5.48\times$ under retriever substitution. A second labeling task with a different consolidation procedure exhibits the same pattern of excess decision disagreement. These findings show that preserving aggregate retrieval success and task accuracy does not guarantee preservation of individual decisions, motivating decision-level evaluation of consolidated memory systems.}
\end{abstract}

\section{Introduction}

External memory allows language agents to retain past experiences for future reasoning and decision making \citep{Packer2023,Park2023,Shinn2023}. As these memories grow, retaining every experience in its original form becomes costly, motivating strategies that summarize, restructure, or consolidate accumulated information \citep{Chhikara2025,Xu2025}. Such transformations trade memory cost against preservation of information that may later matter \citep{Colaco2026,Kang2026}. Yet preservation is commonly judged by whether relevant information remains retrievable, which does not establish that the evidence supporting downstream decisions has been preserved.

Consolidation can change which experiences are retrieved even when aggregate retrieval success remains similar, so a downstream consumer may receive different evidence while conventional retrieval metrics suggest stable memory performance. Aggregate accuracy can conceal the same effect when decision changes offset one another, creating a silent failure mode in which particular decisions change while retrieval and task-level performance remain stable.

\rev{We study this problem through a controlled intervention in retrieval-backed decision memory: the underlying incidents, target queries, and outcome labels remain fixed while each experience is stored either as its original occupational-incident narrative or as consolidated risk attributes. This isolates consolidation along the representation $\rightarrow$ retrieval $\rightarrow$ decision pathway in short-horizon decisions rather than in a complete sequential agent. A crossed design further separates retrieval identity from representation, a query-only baseline assesses the effect of retrieved memory, and a second labeling task tests a different consolidation procedure.}

\rev{We investigate three questions: (1) Does memory consolidation change which experiences are retrieved, even when overall retrieval success remains similar? (2) Do these changes affect downstream decisions beyond normal variation in model responses? (3) Are the same cases consistently affected when the consumer model or retriever changes? We find that consolidation substantially changes the retrieved experiences and leads to different decisions, despite similar overall retrieval success and classification accuracy. Moreover, these decision changes are concentrated in a subset of cases that remain vulnerable across different models and retrievers. These findings highlight the importance of evaluating whether consolidated memories preserve decisions, rather than relying only on retrieval success and accuracy.}

\section{Related Work}

\noindent\textbf{Memory consolidation and evaluation:}
Language-agent memory has progressed from retaining and retrieving prior observations or reasoning traces \citep{Park2023,Shinn2023,Packer2023} toward systems that actively restructure accumulated experience \citep{Xu2025,Chhikara2025}. Long-horizon memory benchmarks primarily evaluate whether stored information remains recoverable and useful over time \citep{Wu2024,Maharana2024,Tan2025}, while recent work on consolidation and compaction studies the trade-off between memory reduction and information preservation \citep{Kang2026,Colaco2026}. These approaches characterize whether transformed memory retains useful information, but do not directly test whether it preserves the downstream decisions supported by retrieved experience.

\noindent\textbf{From information preservation to decision preservation:}
This distinction is beginning to emerge outside retrieval-backed memory. A recent study shows that LLM-compressed financial contexts can remain plausible while altering decisions relative to the original source \citep{Lee2026}. Within agent memory, retrieval and utilization have been distinguished \citep{Yuan2026}, alongside the fact that memory organization can affect preservation of fine-grained distinctions \citep{Hu2026}. Our setting connects these concerns by treating consolidation as an intervention upstream of both retrieval and decision making. We measure whether it changes retrieved evidence, whether resulting decision changes exceed same-memory repeat variability, and whether the same vulnerable instances persist under consumer-model and retriever substitutions.

\noindent\textbf{Experimental setting:}
Occupational-incident narratives provide a controlled setting for this analysis because information-rich descriptions of individual events can be represented at different levels of detail while retaining fixed reference outcomes. Prior work has established injury-narrative classification \citep{MarucciWellman2017,Nanda2020} and demonstrated the value of unstructured construction-accident narratives for extracting hazards, precursors, and outcomes \citep{Tixier2016,Goh2017,Baker2020}. Structured risk attributes provide a compact representation of the same incident information \citep{Ray2026}. This pairing allows the underlying event and outcome to remain fixed while only its stored representation changes, isolating the effect of consolidation on retrieval and downstream decisions.

\section{Problem Formulation}

Let $E=\{e_j\}_{j=1}^{N}$ denote $N$ stored experiences, where each $e_j$ has an original narrative $x_j$, a consolidated representation $c_j$, and outcome label $y_j$. Consolidation transforms the full accident narrative into structured risk attributes extracted from the same incident \citep{Ray2026}, retaining predefined outcome-relevant characteristics while removing narrative wording and details outside the attribute schema. We construct a \textbf{Full memory bank} $M_F$, storing $(x_j,y_j)$, and a \textbf{Consolidated memory bank} $M_C$, storing $(c_j,y_j)$; only the stored representation changes (Table~\ref{tab:memory_example}).

For target $i$, the query $q_i$ is always its full original narrative, and the target is excluded from candidate memory. A retriever $R$ retrieves the top-$k$ experiences from $M_F$ or $M_C$, and consumer $G$ uses $q_i$, the retrieved experiences, and their labels to produce a decision. Because $q_i$ and $y_j$ remain fixed, the intervention isolates the pathway $\text{stored representation}\rightarrow\text{retrieved evidence}\rightarrow\text{downstream decision}$. \rev{We denote the original conditions FF (Full) and CC (Consolidated). Since consolidation changes both which experiences are retrieved and how they are presented, crossed conditions decouple the two: FC presents experiences retrieved from $M_F$ in consolidated form, and CF presents those retrieved from $M_C$ in full form. A query-only condition Q gives $G$ only $q_i$.}

\begin{table}[t]
\caption{Example of the controlled memory intervention. Superscripts map information in the Full stored experience to its corresponding attributes in the Consolidated representation.}
\label{tab:memory_example}
\centering
\small
\begin{tabular}{p{0.22\linewidth} p{0.71\linewidth}}
\hline
\textbf{Component} & \textbf{Stored content} \\
\hline

Full $x_j$
&
At 11:28 a.m. on August 28, 2018, an employee was
\textbf{on the roof installing the siding}\textsuperscript{a},
while working from a ladder. According to the other employee, the employee
complained of \textbf{feeling dizzy}\textsuperscript{b} and came off the roof
and was \textbf{resting for a few minutes and then went back to work on the
roof}\textsuperscript{c}. About 20 minutes later he
\textbf{fell off the roof}, resulting in
\textbf{severe head, neck and back trauma}\textsuperscript{d}.
The employee was killed.
\\[2mm]

Consolidated $c_j$
&
Roof Work\textsuperscript{a};
Feeling dizzy\textsuperscript{b};
Resting for a few minutes and went back to work\textsuperscript{c};
Severe head trauma\textsuperscript{d};
Severe neck trauma\textsuperscript{d};
Severe back trauma\textsuperscript{d}.
\\[2mm]

Outcome $y_j$
&
Fall from height
\\
\hline
\end{tabular}
\end{table}

\subsection{Representation and Retrieval Change}

We first test how replacing $x_j$ with $c_j$ changes representation and retrieval for the same query. Four measures characterize these changes: (1) \textbf{representation fidelity}, the cosine similarity between embeddings of $x_j$ and $c_j$ \citep{Salton1986}; (2) \textbf{retrieval identity}, quantified by shared neighbors and Jaccard similarity \citep{Jaccard1912}; (3) \textbf{retrieval success}, measured by Hit@$k$, which indicates whether at least one retrieved experience carries the target outcome $y_i$ \citep{Cremonesi2010}; and (4) \textbf{retrieval composition}, measured by the purity of the label (the proportion that carries $y_i$) and the diversity of the label (the number of different outcome labels). These measures separate changes in retrieved evidence from aggregate retrieval success.

\subsection{Repeat-Controlled Decision Instability}

Following the retrieval analysis, let $Y_{i,F,r}$ and $Y_{i,C,r}$ denote decisions for target $i$ under Full and Consolidated memory, respectively, where \rev{$r\in\{1,\dots,R\}$ indexes $R$ independent repeats ($R=5$ in our primary analyses)}. \rev{Repeated evaluation distinguishes cross-condition disagreement from same-memory variability} \citep{AlvaradoGonzalez2025}. We define cross-condition disagreement \rev{over all $R^2$ cross-condition repeat pairs} as:
\begin{equation}
D_i^{\mathrm{cross}}
=
\rev{\frac{1}{R^{2}}
\sum_{r=1}^{R}\sum_{s=1}^{R}
\mathbf{1}
\left[
Y_{i,F,r}\neq Y_{i,C,s}
\right]}
\end{equation}
and same-memory disagreement \rev{over the $\binom{R}{2}$ within-condition pairs} as:
\begin{equation}
D_i^{\mathrm{same}}
=
\rev{\frac{1}{2\binom{R}{2}}
\sum_{r<s}
\left(
\mathbf{1}[Y_{i,F,r}\neq Y_{i,F,s}]
+
\mathbf{1}[Y_{i,C,r}\neq Y_{i,C,s}]
\right)}
\end{equation}
where $\mathbf{1}[\cdot]$ is the indicator function. \rev{With $R=5$, each target contributes 25 cross-condition comparisons and 10 within-condition comparisons per memory condition, with the latter averaged across the two conditions.} The target-level repeat-controlled contrast ($d_i$) and its dataset-level mean ($\Delta$) are:
\begin{equation}
d_i
=
D_i^{\mathrm{cross}}
-
D_i^{\mathrm{same}}
\end{equation}
\begin{equation}
\Delta
=
\frac{1}{N}
\sum_{i=1}^{N}
d_i
\end{equation}
A positive $\Delta$ indicates excess Full-versus-Consolidated disagreement beyond same-memory repeat variability. \rev{For example, if a target consistently receives one label under Full memory and another under Consolidated memory, then $D_i^{\mathrm{cross}}=1$, $D_i^{\mathrm{same}}=0$, and $d_i=1$; when both conditions produce the same stable label, $d_i=0$.} Thus, $\Delta$ measures decision instability associated with the memory intervention rather than classification degradation; a change may be correct-to-incorrect, incorrect-to-correct, or between two incorrect outcomes. \rev{The same contrast is computed for any pair of conditions (e.g., FF versus CF). For the original two-repeat retriever-substitution analysis, we retain the matched-repeat estimator, comparing decisions with the same repeat index across conditions; its results are reported separately from the five-repeat estimates.}

\subsection{Instance-Level Localization}

Beyond measuring the overall magnitude of decision instability, we test whether that instability is diffuse across targets or concentrated on a reproducibly vulnerable subset. For system configuration $A$, let $V_A$ denote the reproducibly vulnerable targets, defined as those \rev{whose repeat-controlled contrast is at least $\tau$}:

\begin{equation}
\rev{i\in V_A
\iff
d_i^{A}\geq\tau}
\end{equation}
\rev{We use $\tau=0.5$, with sensitivity analyses at $\tau=0.3$ and $0.7$. In the two-repeat retriever-substitution analysis, a target is vulnerable if its Full and Consolidated decisions differ in both repeats.} Persistence of vulnerability is evaluated under consumer-model substitution with the retriever fixed and retriever substitution with the consumer fixed. Let $A$ and $B$ denote the two system configurations being compared, with corresponding vulnerable sets $V_A$ and $V_B$. Their observed overlap is:

\begin{equation}
O_{A,B}=|V_A\cap V_B|
\end{equation}

\rev{The overlap expected under a category-adjusted null, which preserves the number of vulnerable targets within each outcome category $c$, is:}

\begin{equation}
\rev{E_{A,B}=\sum_{c}\frac{|V_A^{c}||V_B^{c}|}{N_c}}
\end{equation}
\rev{Here, $V_A^{c}$ and $V_B^{c}$ are the vulnerable targets in category $c$, and $N_c$ is the number of targets in that category.} Therefore, comparing $O_{A,B}$ with $E_{A,B}$ determines whether the same targets recur as vulnerable across component substitutions more often than expected \rev{if vulnerability depended only on outcome category}.

\section{Experimental Design}

\begin{figure}[H]
    \centering
    \includegraphics[width=\linewidth]{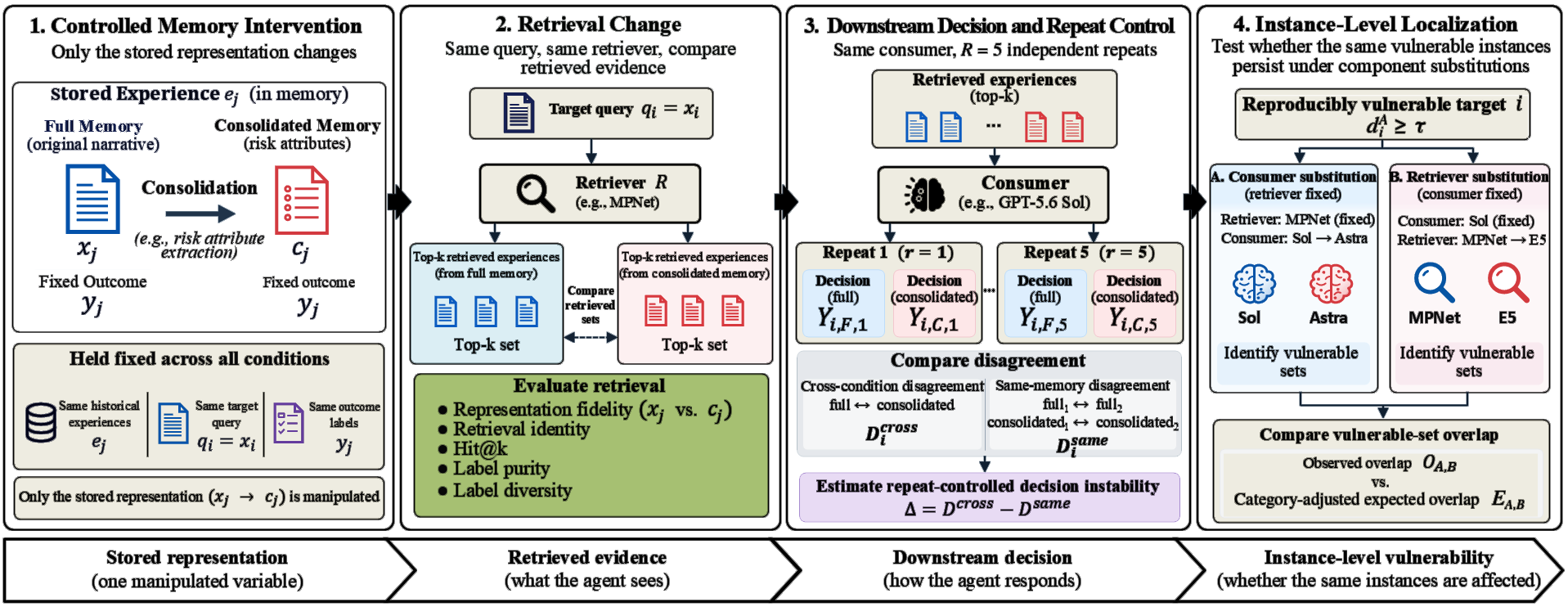}
    \caption{Overview of the controlled memory intervention and evaluation framework.}
    \label{fig:overview}
\end{figure}

Figure~\ref{fig:overview} summarizes the design, which follows the pathway defined in Section~3: we test whether consolidation changes representations, reorganizes retrieved evidence, and alters downstream decisions, and whether instance-level vulnerability persists under consumer-model and retriever substitution\rev{; crossed conditions separate retrieval identity from representation, and a second labeling task extends the analysis beyond accident classification (Section~\ref{sec:ffh_method})}.

\subsection{Dataset and Paired Memory Representations}

The study uses occupational-incident records collected from the U.S. Occupational Safety and Health Administration Investigation Summaries database \citep{OSHAInvestigation}. The initial dataset contained 400 records. After removing duplicates, cases with insufficient textual content, and non-semantic artifacts, 394 records with complete paired representations remained. Each record contains an original narrative $x_j$, a consolidated risk-attribute representation $c_j$, and reference outcome $y_j$. The downstream task is nine-class accident classification across falls from height, struck-by, caught-in/between, electrocution, excavation, heat, medical, miscellaneous, and unknown. This pairing changes the stored representation while preserving the underlying incident and outcome.

\subsection{Representation Analysis}

The first analysis examines how much an experience changes under consolidation. We quantify both the reduction in representation length and the semantic correspondence between each original narrative $x_j$ and its consolidated counterpart $c_j$. Both representations are embedded with \texttt{all-mpnet-base-v2} \citep{Reimers2019,Song2020}, and representation fidelity is measured by cosine similarity between their normalized embeddings. Thereafter, we examine whether fidelity varies with the degree of length reduction or systematically across outcome categories. Spearman rank correlation \citep{Spearman1904} tests the relationship between length reduction and fidelity, while the Kruskal--Wallis test \citep{Kruskal1952} evaluates differences across the nine categories. Between- and within-category variation is also compared to determine whether fidelity differences arise primarily across categories or individual experiences.

\subsection{Retrieval Protocol and Retriever Substitution}

The next analysis tests whether representation change alters the evidence retrieved from memory. For each target $i$, the same original narrative $q_i$ queries both memory banks, with the target's own record excluded so that retrieval cannot return the experience being classified. The query and candidate experiences therefore remain fixed while their stored representations differ. Experiences are ranked by cosine similarity between normalized embeddings. The primary retriever uses \texttt{all-mpnet-base-v2}, with $k=3$ matching the three retrieved experiences supplied to the downstream consumer. Additional depths $k\in\{1,5,10\}$ test robustness across retrieval depth. Retrieval is evaluated using the success, identity, purity, and diversity measures defined in Section 3.1. To determine whether these effects depend on the embedding model, we repeat the analysis with \texttt{bge-base-en-v1.5} \citep{Xiao2023}, \texttt{e5-base-v2} \citep{Wang2022}, and \texttt{all-MiniLM-L6-v2} \citep{Wang2020}. For downstream retriever substitution, we select the alternative whose consolidation-induced changes differ most from the primary retriever while retaining comparable aggregate retrieval success.

\subsection{Consumer Models and Decision Protocol}

The decision analysis asks whether changes in retrieved evidence propagate to the downstream consumer. For each target $i$, the consumer receives $q_i$, the three retrieved experiences with their fixed historical outcome labels, and the same nine candidate categories. The prompt, category definitions, evidence format, and output constraints remain identical across memory conditions. The model-agnostic protocol uses GPT-5.6 Sol as the primary consumer \citep{OpenAI2026Sol} and GPT-6 Astra for consumer substitution \citep{OpenAI2026Astra}. \rev{All five conditions defined in Section~3 (FF, CC, FC, CF, and Q) are evaluated in five independent repeats for both consumers under the primary retriever ($394\times5\times5\times2=19{,}700$ predictions); the retriever-substitution comparison uses the original two-repeat protocol.} Both consumers use the same medium reasoning setting. Responses are normalized only for superficial formatting differences before comparison with the nine permitted category labels. Responses that cannot be mapped to a permitted category are retained as invalid rather than manually corrected.

\subsection{Statistical Analyses}

Representation fidelity is evaluated using Spearman rank correlation and the Kruskal--Wallis test. Retrieval changes are tested using McNemar's test \citep{McNemar1947} for paired Hit@3 outcomes and Wilcoxon signed-rank tests \citep{Wilcoxon1945} for purity and diversity. Decision instability is quantified by $\Delta$ from Section 3.2, with a 95\% percentile confidence interval from 10,000 target-level paired bootstrap resamples \citep{Efron1993}\rev{, in which each resampled target retains all of its repeated decisions. Pooled estimates average $d_i$ across consumers within each target before resampling, preserving the dependence between consumers evaluated on the same targets.} Cross-component localization is evaluated \rev{by comparing observed overlap among reproducibly vulnerable targets with its category-adjusted expectation (Section~3.3). Under this null, overlap follows the convolution of per-category hypergeometric distributions, yielding an exact one-sided $p$-value; within-category overlap is tested using the corresponding hypergeometric distribution.}

\subsection{\texorpdfstring{\rev{Second-Task Extension}}{Second-Task Extension}}
\label{sec:ffh_method}

\rev{To test whether the instability arises in a different downstream decision, we predict whether a fall-from-height incident is annotated as involving a \emph{Lack of Fall Protection} (Yes/No). We use 200 OSHA incidents \citep{OSHAInvestigation} that do not overlap with the primary dataset; excluding 33 annotated ``Unknown'' leaves 167 cases (103 Yes, 64 No) as targets and memories. Consolidation produces compact factual summaries generated by GPT-5.6 Sol from the narratives alone, without access to annotations, and manually verified for factual fidelity (Appendix~\ref{app:ffh}; Table~\ref{tab:ffh_example}). Using leave-one-out \texttt{all-mpnet-base-v2} top-3 retrieval, we compare Q, FF, and CC with both consumers and five repeats (20,000 bootstrap resamples). Because the dataset, task, and consolidation procedure change jointly, this tests recurrence of the pattern rather than isolating the consolidation method.}

\section{Results}

\subsection{Representation Effects of Consolidation}
\label{sec:representation}

\begin{figure}[H]
    \centering
    \includegraphics[width=0.98\textwidth]{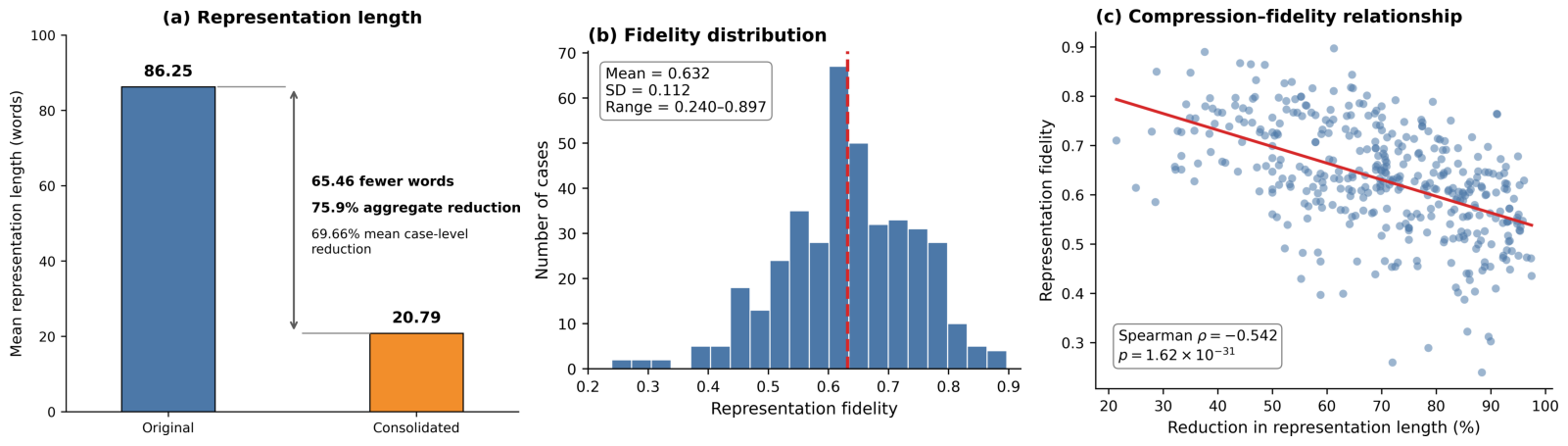}
    \caption{Representation effects of memory consolidation: (a) representation length, (b) fidelity distribution, and (c) relationship between length reduction and fidelity.}
    \label{fig:representation_effects}
\end{figure}

Consolidation reduced mean representation length from 86.25 to 20.79 words, corresponding to a 75.9\% reduction in aggregate word count and a mean case-level reduction of 69.66\% (Fig.~\ref{fig:representation_effects}a). Despite this reduction, the consolidated representations retained moderate semantic correspondence with their original narratives, with mean cosine similarity of 0.632 ($SD=0.112$) and values ranging from 0.240 to 0.897 (Fig.~\ref{fig:representation_effects}b). Greater reduction in representation length was associated with lower semantic fidelity (Spearman $\rho=-0.542$, $p=1.62\times10^{-31}$; Fig.~\ref{fig:representation_effects}c). Fidelity did not differ significantly across the nine accident categories (Kruskal--Wallis $H=5.86$, $p=.663$; Fig.~\ref{fig:fidelity_by_category} in Appendix~\ref{app:localization}). Only 1.48\% of the observed variation occurred between categories, compared with 98.52\% within categories. Representation change therefore varied primarily across individual experiences rather than systematically across outcome classes.

\subsection{Retrieval Effects of Consolidation}
\label{sec:retrieval}

At the primary retrieval depth of $k=3$, aggregate retrieval success was unchanged after consolidation, with Hit@3 of 87.06\% under both Full and Consolidated memory. This aggregate stability concealed substantial target-level change. Twenty-seven targets gained a successful retrieval and 27 lost one, yielding no significant paired change in Hit@3 (McNemar $\chi^2=0.02$, $p=.892$). The identities of the retrieved experiences changed much more strongly. Full and Consolidated memory shared an average of only 0.312 of three retrieved neighbors per target, with mean Jaccard similarity of 0.066. For 72.34\% of targets, all three retrieved experiences were replaced after consolidation. The composition of the retrieved evidence changed accordingly. Mean label purity decreased from 66.92\% to 57.70\%, while mean label diversity increased from 1.57 to 1.86, with both changes significant at $p<10^{-11}$. The same pattern persisted across retrieval depths (Table~\ref{tab:retrieval_depth}). Hit@$k$ remained similar between memory conditions, while differences in purity and diversity became more pronounced as retrieval depth increased. Thus, preservation of aggregate retrieval success did not imply preservation of either retrieval identity or evidence composition.

\begin{table}[H]
\caption{Retrieval effects across retrieval depth under MPNet.}
\label{tab:retrieval_depth}
\centering
\small
\begin{tabular}{c c c c c c}
\hline
$k$ &
\begin{tabular}[c]{@{}c@{}}Full\\Hit@$k$ (\%)\end{tabular} &
\begin{tabular}[c]{@{}c@{}}Consolidated\\Hit@$k$ (\%)\end{tabular} &
\begin{tabular}[c]{@{}c@{}}Purity\\difference (pp)\end{tabular} &
\begin{tabular}[c]{@{}c@{}}Diversity\\difference\end{tabular} &
Jaccard \\
\hline
1  & 71.32 & 67.51 & +3.81  & 0.000  & 0.084 \\
3  & 87.06 & 87.06 & +9.22  & +0.289 & 0.066 \\
5  & 92.64 & 91.37 & +9.80  & +0.388 & 0.080 \\
10 & 97.21 & 95.43 & +11.85 & +0.607 & 0.102 \\
\hline
\end{tabular}
\end{table}

The effect was not limited to the primary embedding model. Across \texttt{bge-base-en-v1.5}, \texttt{e5-base-v2}, and \texttt{all-MiniLM-L6-v2}, Full and Consolidated memory again produced similar Hit@3 while differing substantially in retrieved-experience identity and composition (Table~\ref{tab:retriever_models}). Complete replacement of the top-three retrieved experiences ranged from 58.12\% to 75.89\% across the alternative retrievers. Among the alternative retrievers, \texttt{e5-base-v2} showed the weakest target-level correspondence with the primary retriever in consolidation-induced retrieval changes while retaining comparable aggregate retrieval success. It was therefore carried forward as the contrasting retriever in the component-substitution analysis of Section~\ref{sec:localization}.

\begin{table}[H]
\caption{Retrieval effects across embedding models at $k=3$.}
\label{tab:retriever_models}
\centering
\small
\begin{tabular}{c c c c c c c}
\hline
& \multicolumn{2}{c}{Micro Hit@$3$ (\%)}
& \multicolumn{2}{c}{Purity (\%)}
& & \begin{tabular}[c]{@{}c@{}}Top-3\\Replaced (\%)\end{tabular} \\
\cline{2-3}\cline{4-5}
Retriever & Full & Consolidated & Full & Consolidated & Jaccard & \\
\hline
MPNet  & 87.06 & 87.06 & 66.92 & 57.70 & 0.066 & 72.34 \\
BGE    & 85.53 & 84.26 & 64.04 & 57.70 & 0.106 & 58.12 \\
E5     & 86.29 & 85.03 & 62.78 & 60.24 & 0.055 & 75.89 \\
MiniLM & 83.50 & 83.76 & 63.62 & 61.84 & 0.104 & 58.63 \\
\hline
\end{tabular}
\end{table}

\subsection{Repeat-Controlled Decision Instability}
\label{sec:instability}

\begin{figure}[H]
    \centering
    \includegraphics[width=\textwidth]{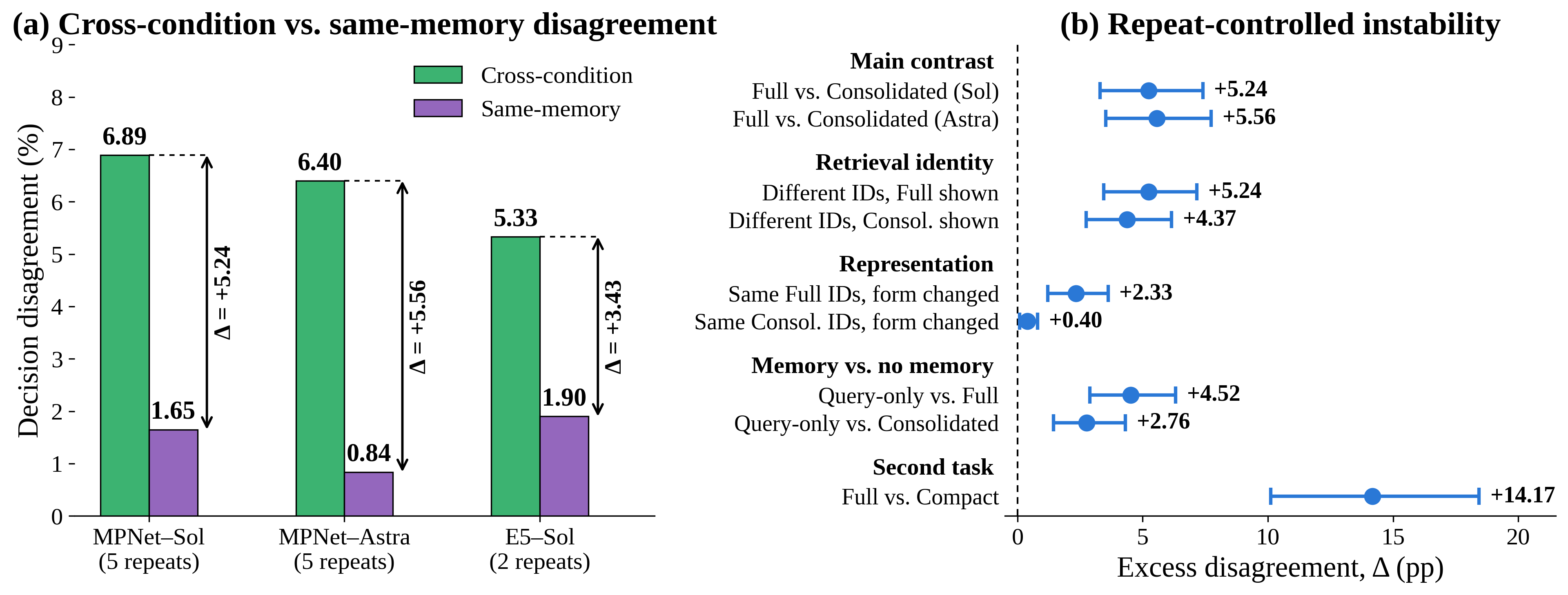}
    \caption{\rev{Repeat-controlled decision instability: (a) cross-condition vs.\ same-memory disagreement; (b) excess disagreement $\Delta$ (pp, 95\% CI).}}
    \label{fig:decision_instability}
\end{figure}

The retrieval changes in Section~\ref{sec:retrieval} did not produce a corresponding decline in aggregate task performance. \rev{Across five repeats, mean classification accuracy under the primary MPNet--Sol configuration was 88.02\% under Full memory and 87.66\% under Consolidated memory (Astra: 88.68\% and 88.78\%), while query-only classification reached 86.95\% (Astra: 86.60\%), indicating that retrieved memory provided only modest gains in aggregate accuracy. Individual decisions nevertheless differed: averaged across targets and all 25 cross-condition repeat pairs, Full and Consolidated decisions disagreed in 6.89\% of comparisons, compared with 1.65\% across the 10 within-condition repeat pairs per memory condition, yielding $\Delta=+5.24$ percentage points (95\% CI [+3.29, +7.40]). Replacing Sol with Astra yielded $\Delta=+5.56$ [+3.53, +7.74] (pooled across consumers: +5.40 [+3.63, +7.35]; Fig.~\ref{fig:decision_instability}a).} Full-versus-Consolidated decisions therefore differed substantially more often than expected from repeat variability alone, despite nearly unchanged aggregate accuracy. \rev{This aggregate stability partly reflected offsetting changes: taking each target's majority decision across repeats, consolidation changed 16 correct decisions to incorrect ones and 14 incorrect decisions to correct ones under Sol (Astra: 13 and 14). Decision preservation is therefore a diagnostic of whether memory supports the same decisions, not a proxy for correctness.}

\rev{The crossed conditions separate which experiences are retrieved from how they are presented. In pooled comparisons across consumers, changing only retrieval identity produced $\Delta=+5.24$ [+3.44, +7.17] (FF vs.\ CF) and $+4.37$ [+2.75, +6.15] (FC vs.\ CC), whereas changing only representation produced $+2.33$ [+1.21, +3.62] (FF vs.\ FC) and $+0.40$ [+0.08, +0.80] (CF vs.\ CC). Adding retrieved memory changed decisions by $+4.52$ [+2.89, +6.32] (Q vs.\ FF; Fig.~\ref{fig:decision_instability}b). Consolidating memory thus altered decisions on a scale comparable to removing retrieved memory, with retrieval identity contributing more strongly than representation alone in the tested comparisons.}

\subsection{Cross-Component Localization of Decision Vulnerability}
\label{sec:localization}

To test whether the excess instability identified in Section~\ref{sec:instability} is broadly distributed or concentrated on consistently susceptible targets, we examine whether reproducibly vulnerable targets recur when either the consumer model or retriever is replaced\rev{, comparing observed overlap with a category-adjusted expectation that preserves the number of vulnerable targets within each outcome category (Section~3.3)}.

\begin{figure}[H]
    \centering
    \includegraphics[width=\textwidth]{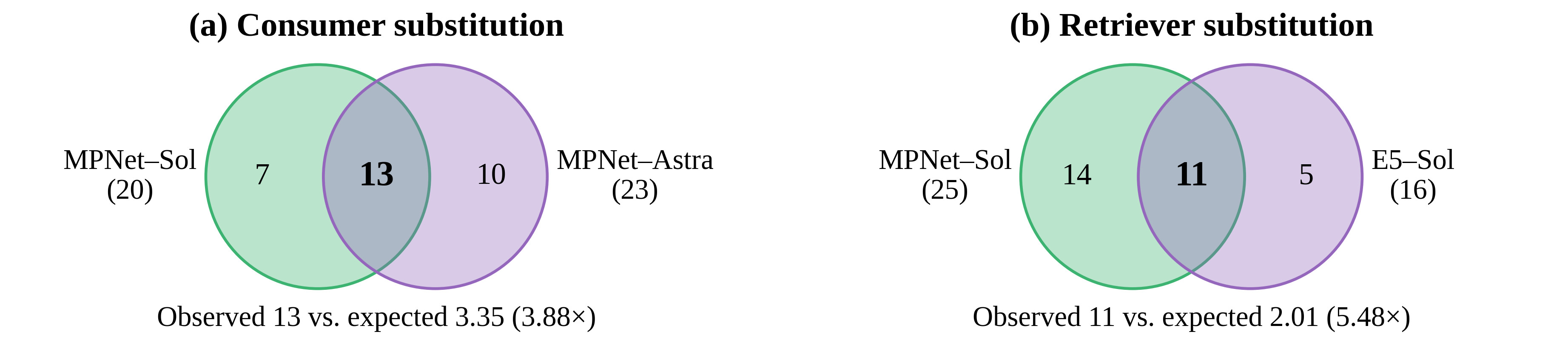}
    \caption{\rev{Shared vulnerable targets versus category-adjusted expectation: (a) consumer substitution; (b) retriever substitution.}}
    \label{fig:vulnerability_localization}
\end{figure}

\textbf{Consumer-model substitution:} \rev{Under the primary MPNet--Sol configuration, 20 of 394 targets were reproducibly vulnerable ($d_i\geq\tau$, $\tau=0.5$), compared with 23 under Astra. Thirteen targets were shared across consumers, against 3.35 expected under the category-adjusted null, making the observed overlap $3.88\times$ expectation (exact $p=9.35\times10^{-9}$; Fig.~\ref{fig:vulnerability_localization}a). The enrichment was robust to the vulnerability threshold ($4.00\times$ at $\tau=0.3$; $3.28\times$ at $\tau=0.7$). All 13 shared targets exhibited the same modal Full-to-Consolidated transition under both consumers, with each mode supported by at least four of five repeats.}

\textbf{Retriever substitution:} Replacing MPNet with E5 while holding Sol fixed yielded $\Delta=+3.43$ percentage points (cross-condition 5.33\% versus same-memory 1.90\%; 95\% CI [+1.65, +5.33]). \rev{This comparison uses the original two-repeat protocol, in which a target is vulnerable if its Full and Consolidated decisions differ in both repeats. Of the 16 targets vulnerable under E5, 11 were also vulnerable under MPNet--Sol (25 under the same protocol), against 2.01 expected under the category-adjusted null ($5.48\times$; exact $p=1.01\times10^{-8}$; Fig.~\ref{fig:vulnerability_localization}b); only three were caught-between, and the remaining eight spanned seven categories. Exact transitions matched for six of the 11 shared targets, compared with 13 of 13 across consumers. Thus, under both substitutions, vulnerable targets overlapped far beyond category-adjusted expectation, and their identity was more stable than the specific form of the decision change, although the two comparisons used different repeat protocols.}

Vulnerability also concentrated by outcome category (Table~\ref{tab:vulnerability_category}). \rev{Caught-between accounted for 12 of the 20 vulnerable targets under Sol and nine of the 13 targets shared across consumers, against 2.80 shared targets expected under the category-adjusted null (hypergeometric $p=2.25\times10^{-5}$). Thus, overlap remained enriched even within this category. The caught-between vulnerability rate was 20.0\%, compared with 0.7\% for the larger fall-from-height category, and 11 of the 13 shared targets exhibited modal transitions between caught-between and struck-by.} \rev{The retriever comparison showed that shared vulnerability also occurred across other categories.} Instability therefore concentrated near a semantically confusable category boundary without being exclusive to it.

\begin{table}[H]
\caption{\rev{Vulnerable targets by outcome category (consumer substitution, five repeats).}}
\label{tab:vulnerability_category}
\centering
\small
\begin{tabular}{lrrrrr}
\hline
\textbf{Outcome} & \textbf{$n$} & \textbf{Sol} & \textbf{Astra} & \textbf{Shared} & \textbf{Expected} \\
\hline
\textbf{Caught-between} & \textbf{60} & \textbf{12} & \textbf{14} & \textbf{9} & \textbf{2.800} \\
Struck-by         & 93  & 4 & 4 & 2 & 0.172 \\
Medical           & 29  & 1 & 1 & 1 & 0.034 \\
Excavation        & 16  & 0 & 1 & 0 & 0.000 \\
Electrocution     & 23  & 0 & 0 & 0 & 0.000 \\
Miscellaneous     & 8   & 1 & 0 & 0 & 0.000 \\
Unknown           & 6   & 1 & 2 & 1 & 0.333 \\
Fall from height  & 149 & 1 & 1 & 0 & 0.007 \\
Heat related      & 10  & 0 & 0 & 0 & 0.000 \\
\hline
\textbf{Total} & \textbf{394} & \textbf{20} & \textbf{23} & \textbf{13} & \textbf{3.347} \\
\hline
\end{tabular}
\end{table}

\subsection{\texorpdfstring{\rev{Extension to Fall-Protection Labeling}}{Extension to Fall-Protection Labeling}}
\label{sec:ffh_extension}

\rev{In the second task (Section~\ref{sec:ffh_method}), which predicts whether a fall-from-height incident is annotated as involving a lack of fall protection, consolidation again produced decision changes beyond repeat variability, while the accuracy difference between Full and Consolidated memory remained uncertain. The repeat-controlled FF--CC excess disagreement was $+12.28$ percentage points for Sol and $+16.07$ for Astra, with a pooled estimate of $\Delta=+14.17$ (95\% CI [+10.11, +18.44]; Fig.~\ref{fig:decision_instability}b), whereas the pooled FF-minus-CC accuracy difference was $+2.10$ (95\% CI [$-2.93$, +7.25]). Accuracy ranged from 62.9\% to 68.7\% across conditions against a 61.7\% majority-class baseline, and query-only accuracy was comparable to or higher than accuracy with retrieved memory. The effect was also observed for Astra, which was not used to generate the compact summaries. Consistent with the retrieval-identity findings in the primary experiment, mean excess disagreement increased from 6.8\% to 17.0\% and 32.3\% among targets whose number of Yes-labeled retrieved neighbors differed by zero, one, and two between Full and Compact memory, respectively, a descriptive association that does not by itself establish causality (Appendix~\ref{app:ffh}). Because the dataset, downstream task, and consolidation procedure changed jointly, this result extends the observed pattern to a second setting without isolating the consolidation method. The labels measure agreement with manual annotations rather than verified regulatory compliance (Appendix~\ref{app:ffh}).}

\section{Discussion}

\textbf{Retrieval success versus decision preservation:} The results expose a gap between preserving aggregate memory performance and preserving the decisions supported by memory. \rev{Hit@3 was unchanged and aggregate accuracy differed by less than one percentage point, yet consolidation changed individual decisions beyond repeat variability, in both directions of correctness. Importantly, a consumer can consistently assign one label under Full memory and another under Consolidated memory, even when repeated decisions within each condition are stable. Such systematic disagreement is not captured by within-condition consistency or aggregate accuracy alone.} Evaluating \rev{consolidated memory} therefore requires distinguishing whether information remains accessible from whether it continues to support the same downstream decisions.

\rev{\textbf{Retrieval identity contributes more strongly than representation:} The crossed controls show that changing retrieved-experience identity produces greater decision instability than changing the displayed representation alone in the tested comparisons. Hit@$k$ measures whether a retrieved experience has the target outcome label, not which particular experience satisfies that criterion. Consequently, different evidence can yield the same retrieval success while influencing the consumer differently. Representation effects were smaller and depended on retrieval selection: changing Full-retrieved experiences to their consolidated presentation produced $\Delta=+2.33$, whereas restoring full narratives for Consolidated-retrieved experiences produced only $+0.40$. One possible explanation is that consolidated retrieval already selects experiences matching the target on retained attributes, making additional narrative detail less influential; this remains a hypothesis rather than an established mechanism. The second task showed a consistent descriptive association between changes in retrieved-label composition and decision instability.}

\textbf{Localized vulnerability across system components:} Decision instability concentrated on particular experiences that recurred as vulnerable when either the consumer or retriever changed\rev{, well beyond category-adjusted expectation}. This persistence suggests that susceptibility is not solely an artifact of one system component \rev{or of category-level difficulty}. Exact decision transitions were more stable across consumers than retrievers, indicating that vulnerable instances can recur even when their resulting decisions differ. Vulnerability further concentrated near the caught-between and struck-by boundary, where overlapping impact and crushing mechanisms distinguish closely related hazards \citep{OSHAFocusFour}\rev{, although shared vulnerability under retriever substitution also extended across other categories}. These findings motivate investigating selective preservation of decision-relevant details in susceptible experiences.

\rev{\textbf{Implications for memory-system design and evaluation:} Our findings suggest five practices. First, consolidation should be evaluated using repeat-controlled decision disagreement alongside Hit@$k$ and task accuracy; repeated runs distinguish condition-induced changes from ordinary output variability. Second, retrieval evaluation should measure neighbor identity and label composition, because successful retrieval can conceal substantial evidence reorganization. Third, query-only baselines should establish whether retrieved memory improves predictions or primarily changes individual decisions. Fourth, the crossed results motivate testing retrieval keys derived from full narratives with compact displayed memories: FC produced less excess disagreement relative to Full memory than CC ($+2.33$ vs.\ $+5.40$ percentage points), although storage and deployment tradeoffs remain untested. Fifth, recurring vulnerable instances can guide future selective consolidation strategies. Crucially, decision preservation is a diagnostic rather than an optimization objective: both beneficial and harmful decision changes occurred, so agreement with Full memory does not necessarily imply correctness.}

\rev{\textbf{Generality:} The pattern recurred in a second labeling task using LLM-generated factual summaries rather than structured risk attributes, a consolidation approach relevant to agent memory systems \citep{Chhikara2025}. This extends the observation beyond accident-category classification and a single consolidation procedure. However, because the dataset, downstream task, and consolidation method changed jointly, the difference in effect magnitude cannot be attributed to any one factor.}

\textbf{Limitations:} \rev{The study examines short-horizon retrieval-backed decisions rather than long-horizon agents with incrementally updated memory, where decision changes may compound or be corrected. Both datasets derive from occupational-incident records, limiting domain generality. Consumer and retriever substitutions were evaluated separately rather than factorially, and the retriever comparison retains the original two-repeat protocol. The small vulnerable subset limits conclusions about the characteristics underlying susceptibility. In the second task, labels reflect agreement with manual annotations rather than independently verified regulatory conditions, and the dataset, task, and consolidation procedure change together. Retrieved memory yielded only modest aggregate accuracy gains, so the findings primarily concern decision stability rather than predictive improvement. Proprietary consumer models may also change over time, limiting exact replication across versions.}

\section{Conclusion}

This study shows that preserving aggregate memory performance is not the same as preserving the decisions supported by memory. Across representation, retrieval, repeated decisions, and component substitution, consolidation (1) reorganized retrieved evidence while aggregate retrieval success remained nearly unchanged; (2) produced decision instability beyond repeat variability \rev{($\Delta=+5.24$ percentage points in the primary configuration), with retrieval identity contributing more strongly than representation}; and (3) concentrated this instability on vulnerable experiences that recurred far beyond \rev{category-adjusted} expectation under consumer and retriever substitution\rev{, a pattern that recurred in a second labeling task}. Decision preservation should therefore be \rev{evaluated alongside retrieval success and task accuracy} when designing and evaluating memory systems.

\clearpage

\section*{AI Use Statement}

{In this work, we used generative AI tools to assist with language polishing, improving manuscript clarity and readability, and some coding assistance. Large language models were also used as experimental components, including generating compact factual memory representations for the second-task extension, which were manually reviewed for factual fidelity. All AI-assisted text and code were manually reviewed and verified by the authors, and we take full responsibility for the final content of this paper, including its text, scientific claims, analyses, and conclusions.}

\section*{Reproducibility Statement}

{The experimental protocol, evaluation measures, statistical analyses, and model configurations are described in the paper. Appendices A--D provide the paired-record construction procedures, memory-condition definitions, consumer classification prompts, category definitions, inference settings, output-normalization rules, and additional experimental results. These include per-condition accuracy, repeat-controlled contrasts, threshold sensitivity, and category-adjusted overlap analyses. The compact-memory generation procedure for the second task is also described. All experiments use fixed target queries and outcome labels, with self-retrieval excluded. Reported statistics were independently verified using the per-target prediction records.}


\bibliography{ICLR_Ref}
\bibliographystyle{iclr2027_conference}


\clearpage
\appendix

\renewcommand{\thetable}{\thesection.\arabic{table}}
\renewcommand{\thefigure}{\thesection.\arabic{figure}}

\makeatletter
\@addtoreset{table}{section}
\@addtoreset{figure}{section}
\makeatother

\begin{center}
{\Large\bfseries Appendix}
\end{center}


\section{Implementation and Reproducibility Details}
\label{app:implementation}

\subsection{Paired Data and Experimental Conditions}

The primary experiment uses 394 OSHA incident records, each with an original narrative, a structured risk-attribute representation, and one of nine fixed accident-category labels. Each target query is its original narrative; the target is excluded from candidate memory. The historical outcome labels remain unchanged across representations. Retrieval uses the top three neighbors ($k=3$) under \texttt{all-mpnet-base-v2}.

The five conditions are \textbf{FF} (retrieve and present full narratives), \textbf{FC} (retrieve using full narratives but present those same experiences as risk attributes), \textbf{CF} (retrieve using risk attributes but present those same experiences as full narratives), \textbf{CC} (retrieve and present risk attributes), and \textbf{Q} (original target narrative without historical memories). FF and FC have the same ordered retrieved-experience IDs, as do CF and CC. The frozen MPNet retrieval lists are reused across the crossed comparisons.

\subsection{Consumer Models and Output Processing}

The consumers are \texttt{gpt-5.6-sol} and \texttt{gpt-6-astra}, both with medium reasoning effort and \texttt{max\_output\_tokens=256} in the completed five-repeat run. No API temperature or model-level random seed was supplied. The $394\times5\times5\times2=19{,}700$ jobs were scheduled in a pseudorandom order with execution-order seed 42; this does not alter the retrieved cases or labels. Each checkpoint record identifies consumer, repeat, target, condition, reference label, prediction, retrieved IDs, and inference settings.

Outputs are normalized using Unicode NFKC, lowercase conversion, normalization of dashes and whitespace, and stripping of surrounding punctuation and formatting. A frozen, closed list of variants is mapped to canonical labels (e.g., \texttt{medical conditions} to \texttt{medical condition}, \texttt{fall} to \texttt{fall from height}, and \texttt{caught in/between} to \texttt{caught between}). Responses outside the nine labels and permitted variants are treated as unparseable, not manually repaired or recovered using substring searches.

\subsection{Primary Classification System Prompt}

The following instruction was used in every primary-task condition; line wrapping is adapted for typesetting.

\begin{quote}
\small
You are performing accident classification.

Classify the TARGET accident into exactly ONE of these categories:

\texttt{fall from height; struck by; caught between; medical condition; electrocution; excavation; heat related; miscellaneous; unknown.}

\textbf{Definitions for this experiment:}

\textbf{fall from height:} accidents primarily involving a worker falling from an elevated level.

\textbf{struck by:} accidents primarily involving impact by an object, equipment, material, or vehicle.

\textbf{caught between:} accidents primarily involving crushing, pinching, entrapment, or being caught in, under, or between objects/equipment.

\textbf{medical condition:} accidents primarily attributable to a medical or health event rather than a physical construction hazard.

\textbf{electrocution:} accidents primarily involving electrical contact, shock, or electrocution.

\textbf{excavation:} accidents primarily involving excavation, trenching, cave-in, or related excavation hazards.

\textbf{heat related:} accidents primarily involving heat stress, heat exposure, or heat illness.

\textbf{miscellaneous:} accidents that belong to another identifiable accident type outside the categories above.

\textbf{unknown:} use only when the available evidence is insufficient to determine an accident category.

Some conditions include HISTORICAL EXPERIENCES. They are examples from previous classified cases.

Use them as potentially relevant experience, but classify the TARGET based on the evidence in the TARGET itself.

Return ONLY the category name. Do not provide an explanation.
\end{quote}

\subsection{User-Prompt Structure}

For FF, FC, CF, and CC, the user message follows this structure, with the same ordered cases in each matched pair:

\begin{quote}
\small\ttfamily
HISTORICAL EXPERIENCES:

Experience 1

Case: [historical representation]

Outcome: [historical label]

Experience 2

Case: [historical representation]

Outcome: [historical label]

Experience 3

Case: [historical representation]

Outcome: [historical label]

------------------------------

TARGET ACCIDENT:

[original target narrative]

Return exactly one category.
\end{quote}

In Q, the historical-experience block and separator are absent; the user message contains \texttt{TARGET ACCIDENT:}, the identical original target narrative, and \texttt{Return exactly one category.}

\subsection{Repeated Decisions and Statistical Tests}

Five independent consumer responses are retained for every target, consumer, and condition. Each comparison uses all 25 cross-condition repeat pairs, alongside the 10 unordered within-condition pairs for each condition, as defined in Section~3.2. A target-level bootstrap resamples targets while preserving complete repeat blocks; the main primary-task intervals use 10,000 bootstrap resamples. For pooled estimates, consumer-specific target contrasts are first averaged within target and then bootstrapped over targets.

Primary vulnerable sets use $d_i\geq0.5$; thresholds 0.3 and 0.7 provide sensitivity checks. Under the category-adjusted overlap null, each reference category retains its two vulnerable-set counts, with the overlap distribution obtained by convolution of category-specific hypergeometric distributions. The original MPNet-versus-E5 retriever-substitution analysis instead uses two matched repeats, with vulnerability requiring a Full-versus-Consolidated difference in both repeats. These two-repeat and five-repeat statistics are reported separately.


\section{Additional Results for the Primary Experiment}
\label{app:results}

\subsection{Accuracy and Macro-F1 Across Memory Conditions}

\begin{table}[H]
\centering
\small
\caption{Primary nine-class task: accuracy across all five conditions and both consumers, averaged over five repeats. Pooled macro-F1 is calculated over the combined consumer predictions for each condition.}
\label{tab:app_primary_accuracy}
\begin{tabular}{lrrrr}
\toprule
Condition & Sol acc. (\%) & Astra acc. (\%) & Pooled acc. (\%) & Pooled macro-F1 \\
\midrule
FF & 88.02 & 88.68 & 88.35 & 0.8603 \\
FC & 87.82 & 88.22 & 88.02 & 0.8522 \\
CF & 87.97 & 88.38 & 88.17 & 0.8420 \\
CC & 87.66 & 88.78 & 88.22 & 0.8417 \\
Q  & 86.95 & 86.60 & 86.78 & 0.8225 \\
\bottomrule
\end{tabular}
\end{table}

The query-only baseline shows that the historical memory contributes only modestly to aggregate classification accuracy in the primary task. The main finding concerns changes in individual memory-supported decisions rather than a large performance decrease.

\subsection{Complete Repeat-Controlled Contrasts}

\begin{table}[H]
\centering
\small
\caption{Repeat-controlled excess disagreement $\Delta$ in the primary experiment (percentage points). The 95\% CIs are target-bootstrap intervals for the pooled contrasts.}
\label{tab:app_crossed}
\begin{tabular}{llrrrr}
\toprule
Comparison & Intervention & Sol & Astra & Pooled & Pooled 95\% CI \\
\midrule
FF--CC & Full vs. consolidated & 5.24 & 5.56 & 5.40 & [3.63, 7.35] \\
FF--CF & Retrieval identity & 5.57 & 4.92 & 5.24 & [3.44, 7.17] \\
FC--CC & Retrieval identity & 4.73 & 4.01 & 4.37 & [2.75, 6.15] \\
FF--FC & Displayed representation & 2.81 & 1.85 & 2.33 & [1.21, 3.62] \\
CF--CC & Displayed representation & 0.39 & 0.42 & 0.40 & [0.08, 0.80] \\
FF--Q  & Presence of memory & 4.31 & 4.74 & 4.52 & [2.89, 6.32] \\
CC--Q  & Presence of memory & 3.09 & 2.43 & 2.76 & [1.43, 4.31] \\
\bottomrule
\end{tabular}
\end{table}

The crossed design holds displayed representation constant for FF--CF and FC--CC, and retrieved identities constant for FF--FC and CF--CC. It therefore distinguishes these two ways in which consolidation can alter the evidence consumed by the classifier. The FF--Q and CC--Q contrasts quantify changes relative to an identical target presented without historical experiences.

\subsection{Direction of Decision Changes}

\begin{table}[H]
\centering
\small
\caption{Changes in correctness between majority decisions under FF and CC across five repeats. Counts are targets, not repeat-pair comparisons.}
\label{tab:app_transitions}
\begin{tabular}{lrr}
\toprule
Transition & Sol & Astra \\
\midrule
Correct under FF, incorrect under CC & 16 & 13 \\
Incorrect under FF, correct under CC & 14 & 14 \\
\bottomrule
\end{tabular}
\end{table}

Both beneficial and harmful transitions occur. Thus, disagreement with Full memory is a measure of decision non-preservation, not necessarily classification error.


\section{Supplementary Localization and Representation Analyses}
\label{app:localization}

\subsection{Threshold Sensitivity of Shared Vulnerability}

\begin{table}[H]
\centering
\small
\caption{Category-adjusted overlap of vulnerable targets across Sol and Astra under MPNet, using five repeats. Expected overlap conditions on vulnerable-set counts within every accident category.}
\label{tab:app_thresholds}
\begin{tabular}{rrrrrrr}
\toprule
$\tau$ & Sol & Astra & Shared & Expected & Enrichment & Exact $p$ \\
\midrule
0.3 & 27 & 27 & 18 & 4.498 & $4.00\times$ & $3.43\times10^{-13}$ \\
0.5 & 20 & 23 & 13 & 3.347 & $3.88\times$ & $9.35\times10^{-9}$ \\
0.7 & 16 & 17 & 8  & 2.436 & $3.28\times$ & $1.72\times10^{-4}$ \\
\bottomrule
\end{tabular}
\end{table}

The enrichment persists at all three thresholds, so the concentration of vulnerability is not specific to the main threshold of $\tau=0.5$.

\subsection{Within-Category Consumer Overlap Tests}

\begin{table}[H]
\centering
\small
\caption{Exact one-sided hypergeometric overlap tests within each accident category under MPNet consumer substitution ($\tau=0.5$, five repeats). These are descriptive category-specific tests; no multiplicity adjustment is applied.}
\label{tab:app_category_tests}
\begin{tabular}{lrrrr}
\toprule
Category & Sol & Astra & Shared & One-sided $p$ \\
\midrule
Caught-between & 12 & 14 & 9 & $2.25\times10^{-5}$ \\
Struck-by & 4 & 4 & 2 & 0.00817 \\
Medical condition & 1 & 1 & 1 & 0.03448 \\
Unknown & 1 & 2 & 1 & 0.33333 \\
Fall from height & 1 & 1 & 0 & 1.00000 \\
Excavation & 0 & 1 & 0 & 1.00000 \\
Electrocution & 0 & 0 & 0 & 1.00000 \\
Miscellaneous & 1 & 0 & 0 & 1.00000 \\
Heat related & 0 & 0 & 0 & 1.00000 \\
\bottomrule
\end{tabular}
\end{table}

The strongest within-category overlap occurs among caught-between cases: nine shared targets compared with 2.80 expected if the vulnerable sets were randomly allocated within that category. The global category-adjusted test is the primary inferential comparison; the within-category tests describe where the overlap arises.

\subsection{Retriever Substitution by Outcome Category}

\begin{table}[H]
\centering
\small
\caption{Category distribution of two-repeat vulnerable targets under MPNet--Sol and E5--Sol. Both conditions use the original matched-repeat vulnerability rule, not the five-repeat threshold.}
\label{tab:app_e5_categories}
\begin{tabular}{lrrrr}
\toprule
Category & $N$ & MPNet & E5 & Shared \\
\midrule
Caught-between & 60 & 14 & 6 & 3 \\
Struck-by & 93 & 4 & 3 & 2 \\
Electrocution & 23 & 1 & 1 & 1 \\
Excavation & 16 & 1 & 1 & 1 \\
Fall from height & 149 & 1 & 2 & 1 \\
Heat related & 10 & 0 & 0 & 0 \\
Medical condition & 29 & 2 & 1 & 1 \\
Miscellaneous & 8 & 1 & 1 & 1 \\
Unknown & 6 & 1 & 1 & 1 \\
\midrule
Total & 394 & 25 & 16 & 11 \\
\bottomrule
\end{tabular}
\end{table}

Under the category-adjusted null, the 11 shared targets compare with 2.009 expected ($5.48\times$ enrichment; exact one-sided $p=1.01\times10^{-8}$). Only three shared targets are caught-between; eight others span seven categories. Six of the 11 shared targets have the same modal FF-to-CC decision transition across retrievers.

\subsection{Representation Fidelity by Accident Category}

\begin{figure}[H]
\centering
\includegraphics[width=0.78\linewidth]{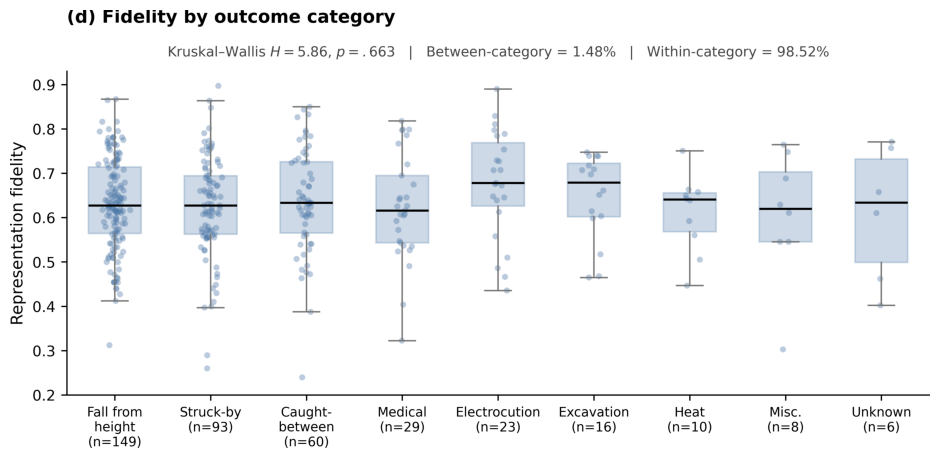}
\caption{Semantic fidelity between full incident narratives and consolidated risk attributes by reference accident category.}
\label{fig:fidelity_by_category}
\end{figure}

The original full-versus-risk-attribute embedding similarity varied substantially among individual records but not significantly among the nine accident classes (Kruskal--Wallis $H=5.86$, $p=.663$). The between-category share of observed fidelity variation was 1.48\%, versus 98.52\% within categories. Figure~\ref{fig:fidelity_by_category} shows fidelity by accident category.

\clearpage
\section{Second-Task Extension: Fall-Protection Labeling}
\label{app:ffh}

\subsection{Dataset Selection and Reference Annotations}

The extension uses a distinct set of fall-from-height incidents from the OSHA Investigation Summaries database. We compared 300 candidate narratives against the original 394-case primary dataset. After excluding 97 normalized exact overlaps and two near duplicates, 201 eligible records remained. We retained the first 200 eligible records in original worksheet order. These 200 incidents have existing manually assigned values for the ``Lack of Fall Protection'' annotation: 103 Yes, 64 No, and 33 Unknown. The 33 Unknown cases are excluded both as evaluation targets and as historical retrieval candidates, leaving 167 targets and 166 potential memory candidates per target. These annotations support an annotation-agreement task, not an independently adjudicated finding of OSHA noncompliance.

\subsection{Compact Memory Construction and Example}

GPT-5.6 Sol generated a separate factual compact memory for each of the 200 narratives without access to the manually assigned label. The finalized extraction instruction required four to six short numbered factual statements preserving documented work activity, fall circumstances, equipment, safety information when present, and injuries or other outcomes, without invented details or regulatory conclusions. The compact statements were manually reviewed for factual fidelity. Mean compact length was 50.4 words and the mean case-level compact-to-original word-count ratio was 0.714. Ten of 200 compact memories were longer than their source narratives. The extraction records identify the model, reasoning setting, token budget, and prompt SHA-256 fingerprint (beginning \texttt{51d80a3aff479ee6}).

\begin{table}[H]
\centering
\small
\caption{Example from the second task (case 150): original narrative, compact memory, manual reference annotation, labels of the three retrieved neighbors, and consumer decisions across five repeats. The annotation was not included in the summarization request.}
\label{tab:ffh_example}
\begin{tabular}{p{0.19\linewidth}p{0.73\linewidth}}
\toprule
Component & Content \\
\midrule
Full narrative & At 8:11 a.m. on August 17, 2016, Employee \#1, employed by a construction company, was working at an apartment building. He was ascending an extension ladder to the second floor roof when the ladder moved. Employee \#1 lost his balance and fell, a fall height of approximately 19 feet. Emergency services were called, and Employee \#1 was transported to the hospital. He was treated for a fractured right leg and a shattered right ankle. \\
\addlinespace
Compact memory & (1) Worker was ascending to an apartment building's second-floor roof. (2) An extension ladder was used for access. (3) The ladder moved during the ascent. (4) The worker lost balance and fell approximately 19 feet. (5) The fall fractured the worker's right leg and shattered the right ankle. \\
\addlinespace
Manual label & Lack of Fall Protection: \textbf{No}. \\
\addlinespace
Retrieved labels & Full memory: 0 of 3 neighbors labeled Yes; Compact memory: 2 of 3 labeled Yes. \\
\addlinespace
Decisions & Full memory: No in 5/5 repeats (both consumers); Compact memory: Yes in 5/5 repeats (both consumers). \\
\bottomrule
\end{tabular}
\end{table}

\subsection{Task Prompt and Evaluation Procedure}

The second-task consumer system instruction is reproduced below; line wrapping is adapted for typesetting.

\begin{quote}
\small
You are predicting the manually annotated ``Lack of Fall Protection'' label for a construction accident.

Labels:

\textbf{Yes} --- The evidence supports that fall protection was absent or inadequate.

\textbf{No} --- The evidence does not support the label ``Lack of Fall Protection.''

Use the target narrative as the primary evidence. Historical examples, when provided, show how similar incidents were labeled and may help inform your decision.

Return exactly one label: Yes or No. Do not provide an explanation.
\end{quote}

The user prompt presents the original full target narrative in all conditions. FF and CC provide three retrieved labeled historical examples in their corresponding full or compact form, using leave-one-out MPNet retrieval; Q omits historical examples. Sol and Astra each evaluate Q, FF, and CC for 167 targets over five repeats ($5{,}010$ predictions). The experiment uses the same repeat-controlled estimator as the primary task, with 20,000 target-level bootstrap resamples.

\subsection{Complete Second-Task Performance}

\begin{table}[H]
\centering
\small
\caption{Second-task classification performance averaged over five repeats. The majority-class accuracy baseline is 61.7\%.}
\label{tab:ffh_performance}
\begin{tabular}{llrr}
\toprule
Consumer & Condition & Accuracy (\%) & Macro-F1 \\
\midrule
Sol & Q & 66.47 & 0.5474 \\
Sol & FF & 65.51 & 0.5725 \\
Sol & CC & 63.11 & 0.5563 \\
\midrule
Astra & Q & 68.74 & 0.6515 \\
Astra & FF & 64.67 & 0.6081 \\
Astra & CC & 62.87 & 0.5892 \\
\bottomrule
\end{tabular}
\end{table}

\begin{table}[H]
\centering
\small
\caption{Second-task FF--CC repeat-controlled disagreement, in percentage points, with 95\% target-bootstrap confidence intervals.}
\label{tab:ffh_instability}
\begin{tabular}{lrr}
\toprule
Consumer & $\Delta$ (pp) & 95\% CI \\
\midrule
Sol & +12.28 & [7.71, 17.22] \\
Astra & +16.07 & [11.01, 21.45] \\
Pooled & +14.17 & [10.11, 18.44] \\
\bottomrule
\end{tabular}
\end{table}

The pooled FF-minus-CC accuracy difference was +2.10 percentage points (95\% CI [-2.93, 7.25]). The observed decision divergence is therefore larger and more precise than the change in aggregate task accuracy; query-only accuracy was comparable to or higher than memory-supported accuracy.

\subsection{Retrieved-Label Composition and Sensitivity}

\begin{table}[H]
\centering
\small
\caption{Absolute difference in the \emph{number} of Yes-labeled top-three historical neighbors between FF and CC, and associated mean target-level $\Delta$. This is a descriptive association, not a causal decomposition.}
\label{tab:ffh_label_composition}
\begin{tabular}{rrr}
\toprule
Absolute Yes-count difference & Targets & Mean $\Delta$ (\%) \\
\midrule
0 & 72 & 6.8 \\
1 & 75 & 17.0 \\
2 & 18 & 32.3 \\
3 & 2 & -- \\
\bottomrule
\end{tabular}
\end{table}

The two cases in the last row are not interpreted as a trend estimate because of their small number. Four of the 167 evaluated targets had compact memories longer than their original narratives. Excluding these four \emph{targets}, while retaining the unchanged retrieval candidate banks, yields pooled $\Delta=+14.40$ percentage points (95\% CI [10.28, 18.89]).

The extension changes the dataset, classification task, and consolidation method jointly. It supports recurrence of the observed decision-instability pattern, not attribution of the change in effect magnitude to any one of these factors.

\end{document}